\documentclass[10pt,twocolumn,letterpaper]{article}

\usepackage{cvpr} 

\usepackage{fancyhdr}
\def\confName{arXiv}
\def\confYear{2026}

\definecolor{cvprblue}{rgb}{0.21,0.49,0.74}
\usepackage[pagebackref,breaklinks,colorlinks,allcolors=cvprblue]{hyperref}
\usepackage{bbding}
\usepackage{multirow}

\def\name{ReferAny4D-136K}
\def\methodname{OVG4D}
\title{Open-World 4D Visual Grounding in Dynamic Point Cloud Sequences}

\author{
    Feng Xiao$^{1}$ \quad Hongbin Xu$^{2}$ \quad Chenhui Yang$^{1}$ \quad Zheng Zhu$^{3}$ \quad Ming Li$^{4}$\\
    $^{1}$South China University of Technology \quad $^{2}$ByteDance Seed \quad $^{3}$GigaAI \quad \\$^{4}$The Chinese University of Hong Kong, Shenzhen \\
}

\begin{document}

\maketitle

\thispagestyle{fancy} 

\begin{abstract}
Current 3D visual grounding approaches struggle in dynamic real-world scenarios where objects move and deform over time, as they are inherently constrained by static environmental assumptions. 
In this work, we introduce 4D visual grounding, a novel task of localizing language-described targets in dynamic point cloud sequences. 
The core challenges include: 1) disturbed observation caused by mutual occlusion among dynamic objects; 2) interfering objects with similar appearance that require motion-aware discrimination; 3) open-world generalization towards unseen dynamic scenes.
To address these challenges, we propose \textbf{\methodname{}}, an \textbf{O}pen-world \textbf{V}isual \textbf{G}rounding framework specifically tailored for \textbf{4D} dynamic scenes.
It operates via a two-stage paradigm that first extracts entity candidates from point cloud sequences and then aligns their dynamic visual representations with textual descriptions, with three key innovations: 1) a visibility-aware neighbor attention module for 4D encoding under intermittent observations; 2) a hierarchical relational context aggregation module to enhance understanding of motion in interfering objects; 3) training on a large-scale, open-world dataset providing diverse dynamic object–text supervision to strengthen generalization.
To support this task, we construct \textbf{\name{}}, the first open-world 4D visual grounding benchmark featuring large-scale point cloud sequences across both indoor and outdoor dynamic scenes, comprising 33K scenes and 136K target-aligned natural language descriptions.
Our method surpasses the 3D and 4D baseline by 7.51\% and 5.77\% in overall localization accuracy.
\end{abstract}
    
\section{Introduction}
\label{sec:intro}

\begin{figure}[t]
  \centering
  \includegraphics[width=1.0\linewidth]{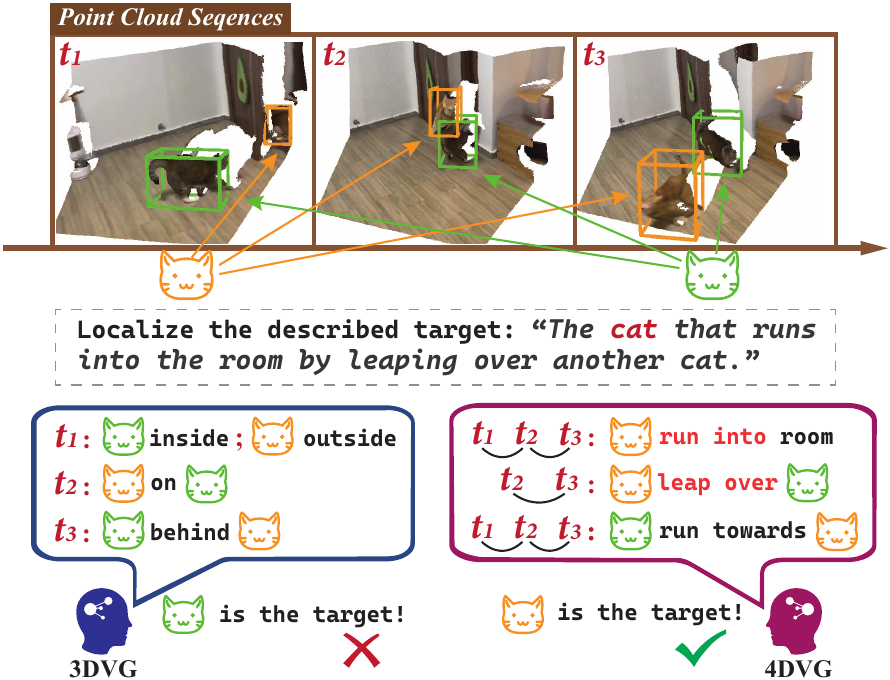}
  \caption{From \textbf{static 3D} grounding to \textbf{dynamic 4D} grounding. Existing 3D visual grounding methods reason over static scenes and mainly exploit appearance or spatial relations, making them ambiguous for dynamic descriptions. We introduce 4D visual grounding, which leverages temporal motion cues and dynamic object relations in point cloud sequences to identify the correct target.}
  \label{fig:teaser}
\vspace{-0.4cm}
\end{figure}

As an emerging spatial understanding task, 3D visual grounding (3DVG) aims to localize the desired objects or regions in 3D space given textual descriptions.
It is a fundamental problem for various spatial perceiving and reasoning applications in real-world scenes, such as autonomous robots \cite{huang2023visual}, AR/VR \cite{grauman2024ego4d}, etc.
Despite the remarkable progress achieved in 3DVG techniques \cite{liu2025survey}, it still fails to handle dynamic real-world scenes, where objects move and deform over time.
Because of the static world assumption in 3DVG, it can only perceive the spatial relative relationships among static objects, but ignores the spatio-temporal relationship under dynamic motions \cite{liu2025mamba4d, zhang20264d}. As shown in Figure \ref{fig:teaser}, existing 3DVG methods can only distinguish the appearance characteristics and the spatial relationships for localization, being agnostic to the dynamic motion in 4D scenes.

In this work, we introduce the novel task of 4D visual grounding (4DVG), which aims to localize the 3d objects in dynamic point cloud sequences using natural language descriptions. 
In contrast to 3DVG, 4DVG aims to capture the spatio-temporal relationship from dynamic scenes, which is aligned with natural language descriptions.
We claim that the core challenges of 4DVG include: 
(1) \textbf{Disturbed observations caused by unexpected mutual occlusion among dynamic objects.} The moving objects in 4D scenes may occlude each other unexpectedly, leading to incomplete observations in the visual inputs \cite{wang2024smiletrack}. Whereas the static 3D cues in 3DVG inherently ignore these potentially occluded observations and fail to handle the disturbed observations in dynamic scenes.
(2) \textbf{Interfering objects with similar appearance that require motion-aware discrimination.} Similar objects in dynamic scenes are difficult to distinguish merely based on static geometric cues defined in 3DVG, because different moving objects might occupy the same spatial region at different times \cite{jia2022egotaskqa}.
(3) \textbf{Open-world generalization towards unseen dynamic scenes.} Conventional 3DVG methods are limited to aligning language descriptions with predefined categories or fixed attributes. In this work, we aim to explore the generalization towards arbitrary categories and complex behavioral descriptions in open-world dynamic environments.
To support the investigation of 4DVG, a comprehensive benchmark is essential. However, existing counterparts either focus on static 3D scenes with language annotations \cite{chen2020scanrefer, achlioptas2020referit3d}, or provide 4D point cloud sequences without natural language grounding labels \cite{liu2022hoi4d, hou2026detany4d}. 
To this end, we present \textbf{\name{}}, the first large-scale open-world 4DVG benchmark for dynamic localization. 
Derived from both real-world sensor data and reconstructed monocular videos, it provides 4D bounding boxes and textual annotations, comprising approximately 33K scenes and 136K natural language descriptions paired with specific targets.

Furthermore, to address the aforementioned challenges in 4DVG, we propose a novel two-stage framework that first extracts 4D segmented point clouds for all candidates and then localizes the target described by the text.
Instead of merely extending 3DVG pipelines to 4DVG, we focus on dynamic spatio-temporal modeling and cross-modal alignment between language and 4D visual representations.
To handle intermittently observed objects under occlusion, we introduce visibility-aware neighbor attention (VANA) into the sequence encoder, replacing temporal max-pooling with validity-masked neighbor attention that incorporates geometry inheritance and physical time displacement to preserve temporal coherence without corrupting aggregation.
To extract discriminative dynamic cues from cluttered scenes, we propose hierarchical relational context aggregation (RCA), where a per-frame object graph resolves local geometric ambiguities among co-visible candidates, and language-conditioned queries then read each object's temporal trajectory while exchanging cross-object relations at the sequence level.
To address open-world generalization, we primarily rely on the diversity and scale of \name{}, which forces the model to learn category-agnostic dynamic representations. Additionally, we optionally integrate lightweight semantic features to further disambiguate visually similar objects.
features through cross-attention interaction.

The main contributions are summarized as follows: 
\begin{itemize}
    \item To the best of our knowledge, \textbf{\name{}} is the first open-world 4DVG benchmark based on 4D point cloud sequences. It comprises approximately \textbf{33K} sequences and \textbf{136K} natural language descriptions across indoor and outdoor environments, enabling localization for any dynamic targets.

    \item We propose a novel two-stage 4DVG framework that first extracts object candidates and then localizes targets by 4D-language alignment, designed to handle the unique challenges of dynamic 4D scenes beyond static 3DVG paradigms. 

    \item We introduce visibility-aware neighbor attention into the 4D encoder, which ensures reliable temporal aggregation under intermittent observations caused by occlusions or reconstruction dropouts by selectively attending to valid neighboring frames.

    \item We design a relational context aggregation module that progresses from per-frame geometric disambiguation to language-conditioned temporal readout and sequence-level cross-object reasoning, enhancing discrimination among visually similar instances.

\end{itemize}

\begin{figure*}[tb]
  \centering
  \includegraphics[width=0.95\linewidth]{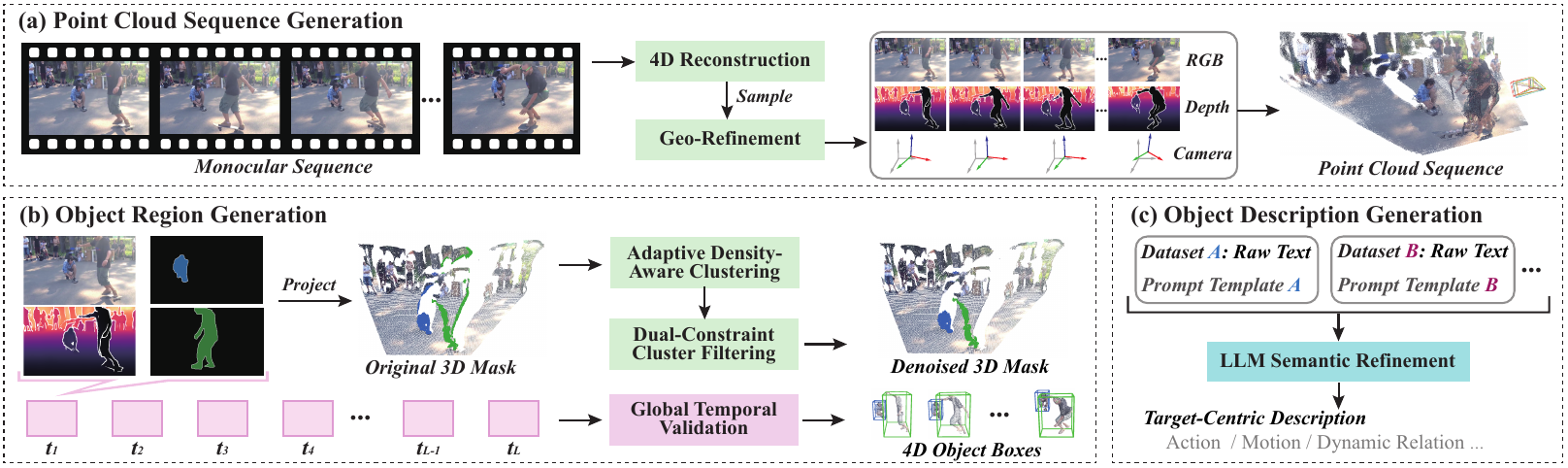}
  \caption{\textbf{The data generation pipeline of \name{} dataset.} Our pipeline comprises three main stages: (a) reconstructing point cloud sequences from existing open-world videos; (b) projecting target 2D masks into the 3D space, followed by adaptive voxel downsampling and a dual-constraint clustering mechanism to eliminate depth-induced artifacts; (c) leveraging the LLM with dataset-specific prompts to distill raw texts into target-centric linguistic descriptions.}
  \label{fig:datapipe}
\vspace{-0.4cm}
\end{figure*}
\section{Related Work}
\label{sec:related}

\noindent\textbf{3D Visual Grounding.}
The task of 3D Visual Grounding (3DVG) aims to localize targets described by natural language within 3D scenes, with the primary challenge lying in cross-modal alignment between vision and language. ScanRefer \cite{chen2020scanrefer} and ReferIt3D \cite{achlioptas2020referit3d} are pioneering 3DVG datasets that construct object-description pairs based on indoor 3D scenes from ScanNet. Subsequently, Multi3DRefer \cite{zhang2023multi3drefer} extends this foundation by incorporating samples for multi-target localization. CityRefer \cite{miyanishi2023cityrefer} and 3EED \cite{li20253eed} represent outdoor 3DVG datasets focused on urban street environments. Existing 3DVG research predominantly adopts two mainstream frameworks: single-stage and two-stage approaches \cite{liu2025survey}. Single-stage methods typically follow a 3D object detection paradigm, taking a complete scene point cloud as input and directly regressing the target 3D bounding box \cite{jain2022bottom, wu2023eda, luo20223d}. In contrast, two-stage methods first extract class-agnostic object candidates from the scene using pre-trained models, and then localize the target through multi-modal encoding \cite{huang2022multi, guo2023viewrefer, chang2024mikasa, xiao2026lsvg}. However, 3DVG tasks are inherently limited to understanding static scenes at a single temporal snapshot, whereas real-world localization often involves dynamic targets or evolving environments. 

\noindent\textbf{4D Point Cloud.}
Learning from 4D point cloud sequences is vital for dynamic scene understanding. P4Transformer \cite{fan2021point} first applied Transformers to such sequences via 4D convolution and global self-attention, yet its complexity hinders long-sequence scalability. To address this, PPTr \cite{wen2022point} employs primitive planes as compact intermediates, enabling efficient long-term context aggregation through hierarchical point-primitive Transformers. LeaF \cite{liu2023leaf} uses rotation-equivariant networks to learn regional frames for explicit geometry-motion factorization. Mamba4D \cite{liu2025mamba4d} introduces a pure state-space architecture for scalable long-sequence modeling. Beyond general representations, task-specific models have advanced 4D semantic and action segmentation \cite{wang2024semantic, jing2024x4d}. While these works tackle long-range dependencies and geometry-motion disentanglement, they remain purely visual and lack open-world cross-modal understanding.

\section{\name{}}

\begin{table*}[htb]
    \caption{\textbf{Comparison with existing datasets.} 
    Unlike static 3DVG benchmarks, our benchmark provides large-scale, temporally coherent indoor and outdoor point cloud sequences with 4D text-object annotations for dynamic spatial reasoning.}
     \label{tab:dataset_comparison}
    \centering
    \fontsize{8pt}{9pt}\selectfont
    \tabcolsep=3pt
    \begin{tabular}{l|ccccccc|c}
        \toprule
        \textbf{Dataset} & \textbf{Task}& \textbf{Modality} & \textbf{Temporal} & \textbf{Environment} & \textbf{Scenes} & \textbf{Descriptions} & \textbf{Annotation} & \textbf{Cross-Scene Test} \\
        \midrule
        ScanRefer &3DVG &PC(+RGB-D) & Static & Indoor & 800 & 51,583 & 3D Box+Text &\XSolidBrush  \\
        Nr3D &3DVG& PC(+RGB-D) & Static & Indoor & 707 & 41,503 & 3D Box+Text &\XSolidBrush \\
        Multi3DRefer &3DVG & PC(+RGB-D) & Static & Indoor & 800 & 61,926 & 3D Box+Text &\XSolidBrush \\
        CityRefer &3DVG & PC & Static & Outdoor & 34 & 35,196 & 3D Box+Text &\XSolidBrush  \\
        3EED &3DVG &LiDAR(+RGB) & Static & Outdoor & 20,367 & 22,439 & 3D Box+Text & \Checkmark \\
        \midrule
        \textbf{\name{}} &4DVG & \textbf{PC Seq.(+RGB-D)} & \textbf{Dynamic} & \textbf{Indoor+Outdoor} & \textbf{33,370} & \textbf{136,490} & \textbf{4D Box+Text} & \textbf{\Checkmark} \\
        \bottomrule  	
    \end{tabular}
\vspace{-0.4cm}
\end{table*}

\subsection{Data Construction}
\name{} is constructed on diverse datasets, including MeViS \cite{ding2023mevis}, ViCaS \cite{athar2025vicas}, YouTube-VOS \cite{xu2018youtube}, DAVIS \cite{perazzi2016benchmark}, EgoDynamic4D \cite{huang2026understanding}, HOI4D \cite{liu2022hoi4d} and ScanRefer \cite{chen2020scanrefer}. The 3DVG dataset ScanRefer is regarded as single-frame sequences to enrich geometric priors, which is only used for training. HOI4D and DAVIS are used exclusively for cross-scene generalization evaluation and are not included in training. The geometric information of EgoDynamic4D (from ADT \cite{pan2023aria} scenes), HOI4D, and ScanRefer (from ScanNet \cite{dai2017scannet} scenes) is derived from real-world sensor depth, while for the remaining datasets, it is obtained by using advanced depth estimation models and denoising strategies. 

Constructing a large-scale 4DVG dataset presents significant challenges, primarily due to severe depth ambiguities, temporal inconsistencies, and the lack of linguistic descriptions. To overcome these challenges, we design a comprehensive data generation pipeline, as illustrated in Figure \ref{fig:datapipe}, that transforms raw in-the-wild sequences into a unified 4DVG benchmark. Our pipeline comprises three core stages:

\paragraph{Point Cloud Sequence Generation.}
We integrate global topology recovery and local geometry refinement to reconstruct point cloud sequences from monocular videos. We first employ MegaSaM \cite{li2025megasam} to estimate initial camera poses and depth maps for robust global topology recovery. However, because this paradigm inherently maintains low-resolution disparity maps, it is prone to over-smoothing artifacts at object boundaries. To recover fine-grained geometric details and sharp object boundaries, we employ MapAnything \cite{keetha2026mapanything} as a feed-forward geometry refiner in the second stage. We feed RGB frames, camera poses, intrinsics, and coarse depth maps from the first stage as geometric priors. These robust geometric priors reduce the susceptibility of pure feed-forward models to pose and scale drift when processing long dynamic sequences, which typically stems from the lack of global optimization constraints. Consequently, the Transformer model can fully dedicate its representational capacity to predicting high-frequency local ray depths. MapAnything effectively refines blurred boundaries in coarse depth maps while filtering out erroneous point-wise depth predictions.

\paragraph{Object Region Generation.}
For most datasets that only provide 2D instance annotations, we obtain per-frame 3D mask representations by lifting 2D segmentation masks into 3D space. To mitigate noise from inconsistent depth and segmentation, we propose an object region generation pipeline that elevates reliability from spatial to temporal dimensions through three key modules. First, \textit{Adaptive Density-Aware Clustering} dynamically estimates local voxel density to set data-driven DBSCAN parameters, extracting geometric priors including depth bounds and centroid from the dominant cluster without manual tuning. Second, \textit{Dual-Constraint Cluster Filtering} leverages these priors to enforce strict depth consistency and spatial proximity constraints, effectively removing floating artifacts and background outliers while preserving coherent foreground fragments. Finally, \textit{Global Temporal Validation} assesses cross-frame point retention ratios to identify and discard targets suffering from severe reconstruction degradation or dynamic occlusions throughout the sequence. \textit{Detailed algorithms are provided in the supplementary material.}

\paragraph{Object Description Generation.}
Target-centric textual supervision is crucial for precise 4DVG. Since raw annotations typically fail to meet the requirements of 4DVG tasks, we employ a large language model (LLM)-based refinement pipeline to distill standardized descriptions from the original text. These descriptions explicitly encode dynamic semantics, including motion, action, and spatio-temporal relations with other objects. To ensure accurate target-oriented supervision and mitigate LLM-generated noise, all descriptions undergo manual verification to guarantee strict object focus, with standardization through \texttt{spaCy} tokenization for clear cross-modal alignment.

\subsection{Dataset Comparison}
As shown in Table \ref{tab:dataset_comparison}, unlike existing static point cloud datasets such as ScanRefer \cite{chen2020scanrefer}, Nr3D \cite{achlioptas2020referit3d}, Multi3DRefer \cite{zhang2023multi3drefer}, CityRefer \cite{miyanishi2023cityrefer}, or the static LIDAR 3EED \cite{li20253eed}, \name{} provides temporally coherent point cloud sequences with 4D mask-derived box annotations, enabling true dynamic spatial reasoning rather than static snapshot localization. 
\name{} serves as a comprehensive benchmark comprising both a large-scale training set and held-out evaluation subsets. Specifically, sequences from DAVIS and HOI4D are reserved exclusively for cross-scene generalization testing to ensure strict scene-level disjointness from the training distribution. It comprises 33,370 indoor and outdoor scenes and 136,490 natural language descriptions. 
Each sample comprises synchronized multi-modal streams: point cloud sequence, RGB images, depth maps, camera intrinsics and poses, natural language description, and 4D bounding boxes for the described target. The standard sequence length $L$ is set to 30. \textit{More details on dataset sources are provided in the supplementary material.}

\begin{figure*}[t]
  \centering
  \includegraphics[width=0.95\linewidth]{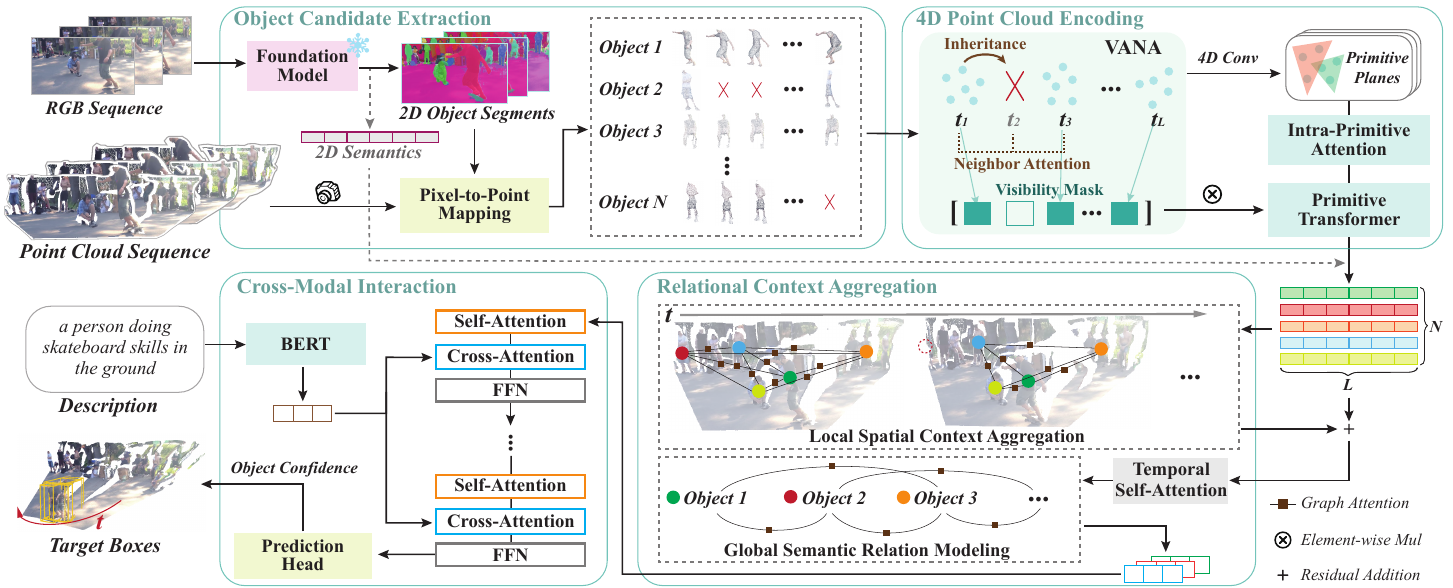}
  \caption{\textbf{Overall architecture of \methodname{}.} 
    Our framework adopts a two-stage paradigm that first extracts candidate objects and then performs multi-modal encoding and alignment. Specifically, object-level 4D point cloud sequences are isolated via 2D-to-3D mask projection and refined through clustering-based denoising. These candidates are then encoded by a PPTr backbone augmented with the VANA module to handle intermittent observations, followed by the RCA module that captures both local spatial details and global temporal dependencies via graph attention. Finally, a Transformer decoder aligns the aggregated visual features with text tokens through explicit cross-attention to predict the target.
    }
  \label{fig:model}
\vspace{-0.4cm}
\end{figure*}

\section{4DVG}
\label{sec:4dvg}
We propose \methodname{}, a 4DVG framework tailored for dynamic point cloud sequences. As shown in Figure \ref{fig:model}, it introduces two key innovations beyond the standard detect-then-localize pipeline: a 4D encoder with VANA to handle non-continuous observations, and a hierarchical RCA module to explicitly model spatiotemporal dependencies, followed by cross-modal alignment for target localization.

\subsection{Object Candidate Extraction}
To obtain geometrically accurate object instances, we first extract 2D masks via EntitySAM \cite{ye2025entitysam} and lift them to 3D through camera-guided projection. 
Crucially, to address the inevitable floating artifacts and background clutter introduced during this lifting process, we propose a clustering-based denoising strategy that enforces strict depth consistency and spatial proximity constraints. Furthermore, we ensure temporal reliability by discarding instances whose valid point retention ratio falls below 50\%, effectively filtering out frames suffering from severe reconstruction degradation.

\subsection{4D Point Cloud Encoding}
To efficiently model temporal dependencies in 4D point clouds, we employ the Point Primitive Transformer (PPTr) \cite{wen2022point} as our backbone. PPTr introduces primitive planes as compact mid-level representations and maps object-level point sequences $S_i$ into spatiotemporal features. However, view-dependent occlusions and reconstruction dropouts yield intermittent object observations. Under such sparsity, the conventional temporal max-pooling in 4D tube embedding is brittle: it cannot selectively ignore unreliable neighbors and may amplify responses from frames that are only partially observed or proxied by inherited geometry.

To address the limitations of temporal max-pooling and handle intermittent observations, we propose the \textbf{visibility-aware neighbor attention (VANA)} module to improve original 4D convolutions. Instead of max-pooling, VANA dynamically weighs the contribution of the preceding and succeeding frames within each temporal kernel:
\begin{equation}
\mathbf{e}_t = \sum_{k=1}^{K} {softmax(s_{t,k} + b_k + m_{t,k})} \mathbf{h}_{t,k},
\end{equation}
where $\mathbf{h}_{t,k}$ denotes the feature of the $k$-th neighbor, $s_{t,k}$ is the raw attention score, $b_k$ is a learnable relative-time bias, and $m_{t,k}$ acts as a visibility mask. To further make the 4D convolution aware of visibility, we inherit the geometric representation from the most recent valid frame when an object yields no points, preserving spatial coordinates for neighborhood searches. This inherited geometry is strictly utilized for local spatial context aggregation within VANA and is explicitly masked out in the final bounding box prediction. Simultaneously, the temporal gap between actual observations is fed into a displacement MLP to explicitly encode the duration of absence, and distinct learnable embeddings are employed to differentiate between ``missing neighbors'' and ``missing self'' states. Crucially, the features of these unobserved frames are zeroed out before subsequent Transformer layers, ensuring that inherited geometry is exclusively used for local spatial aggregation rather than genuine observations. The final object features are denoted as $\mathbf{F}\in\mathbb{R}^{N\times L\times C}$.

\subsection{Relational Context Aggregation}
While the 4D encoder extracts temporal features, it treats objects in isolation, missing the inter-object interactions crucial for precise grounding. To address this, we propose a hierarchical \textbf{relational context aggregation (RCA)} module. At the \textit{local stage}, we build a per-frame graph to capture spatial relations among co-visible objects, using box embeddings to resolve visual ambiguities. At the \textit{global stage}, we compress each object's temporal features into a language-conditioned query that selectively reads from frame-level temporal memory, and then refine it via graph attention over all objects to capture cross-object dependencies.

\paragraph{Local Spatial Context Aggregation.}
Object interactions at each timestep $t$ form the foundation for understanding long-term dynamics. To aggregate this local spatial context, we construct a relational graph $\mathcal{G}_t = (\mathcal{V}_t, \mathcal{E}_t)$, where an observability-derived mask $\mathbf{M}^t \in \{0, 1\}^N$ restricts information flow to currently visible candidates. We first embed the 3D bounding box parameters of each candidate into its visual representation to form the initial node feature $\mathbf{f}_i^t$. Conditioned on $\mathbf{M}^t$, we compute an adjacency matrix $\mathbf{A}^t$ and inject geometric edge biases via a learnable Multi-Layer Perceptron (MLP), enabling the model to distinguish between different spatial relations during aggregation. The feature $\mathbf{f}_i^t$ of the $i$-th object is then refined by aggregating contextual cues from its valid spatial neighbors $\mathcal{N}_i^t$:

\begin{equation}
    \mathbf{h}_i^t = \mathbf{f}_i^t + \sum_{j \in \mathcal{N}_i^t} \alpha_{ij}^t \mathbf{W}_v \mathbf{f}_j^t \cdot M_i^t,
\end{equation}
where $\alpha_{ij}^t$ denotes the attention weight derived from $\mathbf{A}^t$, and $\mathbf{W}_v$ is a learnable projection matrix. The residual connection preserves the original object-level identity, while the multiplicative gating by $M_i^t$ guarantees that empty or invalid observations contribute zero gradient to the spatial aggregation.

\paragraph{Global Semantic Relation Modeling.}
While local aggregation captures instantaneous geometry, unambiguous 4D grounding requires reasoning over long-term temporal dynamics and cross-object relations. We first aggregate the locally enhanced sequence $\{\mathbf{h}_i^t\}_{t=1}^{L}$ for object $i$ across visible frames via masked mean-pooling to form a coarse holistic state descriptor $\mathbf{q}_i$. To align the visual query with the text description, we update $\mathbf{q}_i$ via cross-attention over the language tokens. Crucially, instead of performing costly sequence-level self-attention across all objects and frames, we retain the raw frame-level features as keys and values, and let the language-conditioned query $\mathbf{q}_i$ selectively read from this temporal memory using spatio-temporal relation biases about relative spatial offsets and normalized time gaps:
\begin{equation}
    \tilde{\mathbf{q}}_i = \mathbf{q}_i + \sum_{t=1}^{L} \alpha_{i,t} \mathbf{W}_v \mathbf{h}_i^t,
\end{equation}
where $\alpha_{i,t}$ is the attention weight modulated by the spatio-temporal biases. Frame-level features serve only as a temporal memory for the query to read from. The output remains a single object-level query, avoiding the quadratic cost of full sequence interaction while retaining motion details that mean-pooling would blur. Finally, to model cross-object interactions, we construct a sequence-level scene graph connecting all entities and refine each query $\tilde{\mathbf{q}}_i$ via graph attention over the holistic descriptors $\{\mathbf{q}_j\}_{j=1}^{N}$, where the attention weights are biased by the geometric relations between temporally pooled bounding boxes. The resulting representation $\mathbf{z}_i$ integrates local geometry, language cues, temporal dynamics, and global scene context into a discriminative, object-level descriptor for precise grounding.

\begin{table*}[tb]
 \caption{\textbf{Comparison with representative baselines.} All methods use the same pre-extracted proposals to ensure fair evaluation. The ``2D Feat.'' column indicates whether additional 2D features are used to enhance 3D or 4D encoding.}
  \label{tab:main_results}
    \centering
    \fontsize{8pt}{9pt}\selectfont
    \setlength{\tabcolsep}{4pt}
    \begin{tabular}{l|cc|ccccccc}
        \toprule
        \multirow{2}{*}{\textbf{Method}} & 
        \multirow{2}{*}{\textbf{Inference}} & 
        \multirow{2}{*}{\textbf{2D Feat.}} & 
        \multicolumn{2}{c}{\textbf{Overall} $\uparrow$} & 
        \multicolumn{2}{c}{\textbf{Positive(76.1\%)} $\uparrow$} & 
        \textbf{Negative(23.9\%)} $\uparrow$ &
         \multicolumn{2}{c}{\textbf{Temporal} $\uparrow$} \\
        \cmidrule(lr){4-5} \cmidrule(lr){6-7} \cmidrule(lr){8-8} \cmidrule(lr){9-10}
         &  & & Acc@0.25 & Acc@0.5 & Acc@0.25 & Acc@0.5 &Acc & Acc@0.25 & Acc@0.5  \\
        \midrule
        M3DRef-CLIP \cite{zhang2023multi3drefer} &PC &CLIP &36.46  &31.12  &30.95 &23.95 &\textbf{54.02} &50.66  &25.06  \\	
         MiKASA \cite{chang2024mikasa} &PC   &-  &34.31  &29.06 &31.27  &24.36 &44.04 &44.61  &23.55 \\  
        3D Encoder+T-Trans. &PC Seq.&- &33.75 &27.47 &34.31 &26.06 &31.98 &41.67 &25.31 \\	
        4D Encoder+T-Trans. &PC Seq.&- &37.84 &30.62 &39.97 &30.48 &31.07 &46.09 &29.42 \\
        \textbf{\methodname{}} &PC Seq.&- &\textbf{43.61} &\textbf{35.02} &\textbf{47.25} &\textbf{35.98} &31.99 &\textbf{52.79} &\textbf{34.36} \\
        \midrule   																	
        \textbf{\methodname{}}\textit{+CLIP} &PC Seq.&CLIP &51.61 &41.25 &57.03 &43.43 &34.28  &62.21	&41.62 \\			
        \textbf{\methodname{}}\textit{+EntitySAM} &PC Seq.&EntitySAM &\textbf{52.39}  &\textbf{41.87}  &\textbf{58.17} &\textbf{44.35} &33.95  &\textbf{63.40}  &\textbf{42.20}  \\				
        \bottomrule
    \end{tabular}
\end{table*}

\subsection{Cross-Modal Interaction}
Using the context-enriched object representations $\mathcal{Z} = \{\mathbf{z}^i\}_{i=1}^N$ from the hierarchical graph reasoning module, we perform cross-modal alignment with the textual query. The textual description $\mathcal{T}$ is first encoded with a pre-trained language model to produce a sequence of text token embeddings $\mathbf{F}_{text}$. We employ a Transformer decoder to enable explicit bidirectional interaction between visual objects and linguistic tokens. Specifically, we treat the object representations $\mathcal{Z}$ as queries and the text embeddings $\mathbf{F}_{text}$ as keys and values in a multi-head cross-attention mechanism:
\begin{equation}
    \mathbf{H}_{cross} = \text{Decoder}\left(\mathcal{Z}, \mathbf{F}_{text}\right)
\end{equation}
where $\mathbf{H}_{cross} \in \mathbb{R}^{N \times d}$ denotes the multi-modal object features. This decoder-based design allows each object candidate to selectively attend to relevant textual descriptions. We then compute the target score for each object using an MLP prediction head. During inference, the object with the highest probability is selected as the target. Since the first-stage extraction inherently discards frames with severe occlusion or reconstruction degradation, the selected 4D tube yields no valid bounding box prediction for the invisible timesteps. 

\subsection{Optimization Objectives}
Following the standard paradigm of two-stage 3DVG models \cite{huang2022multi, guo2023viewrefer, chang2024mikasa}, we formulate the grounding task as a multi-class classification problem over the candidate set. Given the multi-modal compatibility scores computed by the prediction head, we employ the Cross-Entropy loss to supervise the probability distribution:
\begin{equation}
    \mathcal{L}_{loc} = - \sum_{i=1}^N y^i \log(p^i),
\end{equation}
where $y^i \in \{0, 1\}$ is the ground-truth indicator and $p^i$ is the predicted probability for the $i$-th candidate. 
To prevent overfitting to scene priors, we introduce an InfoNCE loss \cite{radford2021learning} that directly supervises text-object feature similarity by pulling positive pairs and pushing negatives in the joint embedding space.
The overall training objective is a weighted sum of the two losses:
\begin{equation}
    \mathcal{L} = \mathcal{L}_{loc} + \lambda \mathcal{L}_{nce},
\end{equation}
where $\lambda$ balances the contribution of the explicit feature alignment. 
\section{Experiments}

\subsection{Implementation Details}
For training, we use sequence-consistent geometric augmentation (random Y-axis rotation, scaling, and translation, each applied with 50\% probability and identically across frames) to preserve temporal coherence, and stochastic context sampling with shuffled distractors to reduce memory costs, balance positives and negatives, and prevent overfitting to scene-specific priors. To ensure a fair comparison with existing baselines, we adopt BERT \cite{kenton2019bert} as the text encoder and fine-tune only the last four layers while freezing the remaining parameters. We train the model for 30 epochs with a batch size of 32. Specifically, we compare against four baselines: two adapted 3DVG methods (MiKASA \cite{chang2024mikasa} and M3DRef-CLIP \cite{zhang2023multi3drefer}) and two temporal aggregation variants (3D/4D Encoder + Temporal Transformer). \textit{(Additional experimental settings, metrics, and detailed configurations for these baselines are provided in the supplementary material.)}

\begin{figure*}[htb]
  \centering
  \includegraphics[width=1.0\linewidth]{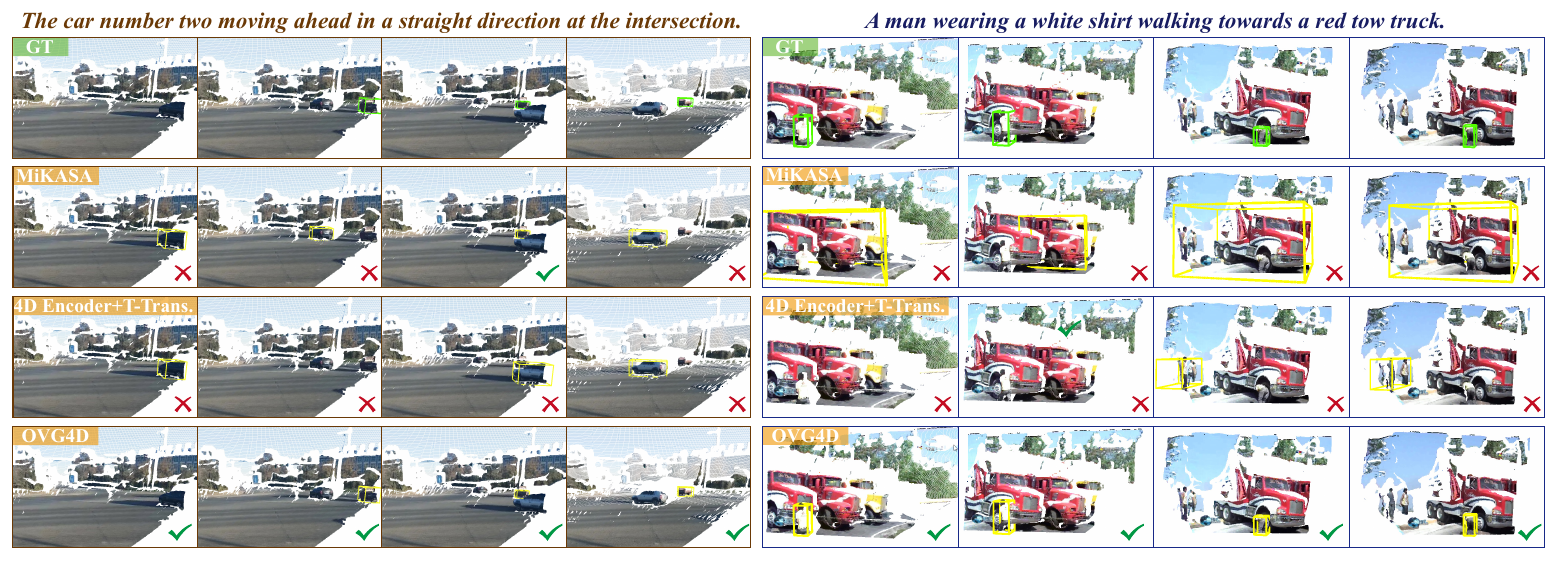}
  \caption{\textbf{Qualitative comparison with representative 3D and 4D baselines.} Green and yellow boxes denote ground truth (GT) and predictions, respectively. The static 3D baseline yields temporally inconsistent predictions, while the simple 4D baseline tends to mislocalize to similar distractors. In contrast, our method accurately localizes the target and maintains robust temporal coherence.}
  \label{fig:qualitative}
\vspace{-0.4cm}
\end{figure*}

\begin{table*}[bt]
  \caption{\textbf{Cross-scene generalization results.} DAVIS and HOI4D are unseen samples from source domains excluded during training.}
  \label{tab:generalization}
  \centering
  \fontsize{8pt}{9pt}\selectfont
  \setlength{\tabcolsep}{1.5pt}
  \begin{tabular}{l|ccccccc|cccc}
      \toprule
      \multirow{3}{*}{\textbf{Method}} & 
      \multicolumn{7}{c|}{\textbf{DAVIS}} & 
      \multicolumn{4}{c}{\textbf{HOI4D}} \\
      \cmidrule(lr){2-8} \cmidrule(lr){9-12}
       & \multicolumn{2}{c}{\textbf{Overall} $\uparrow$} & 
       \multicolumn{2}{c}{\textbf{Positive(87.5\%)} $\uparrow$} & 
       \textbf{Negative(12.5\%)} $\uparrow$ & 
       \multicolumn{2}{c}{\textbf{Temporal} $\uparrow$} &
       \multicolumn{2}{c}{\textbf{Positive(\textgreater99.9\%)} $\uparrow$} & 
       \multicolumn{2}{c}{\textbf{Temporal} $\uparrow$} \\
      \cmidrule(lr){2-3} \cmidrule(lr){4-5} \cmidrule(lr){6-6} \cmidrule(lr){7-8}
      \cmidrule(lr){9-10} \cmidrule(lr){11-12}
       & Acc@0.25 & Acc@0.5 & Acc@0.25 & Acc@0.5 & Acc & Acc@0.25 & Acc@0.5 &
       Acc@0.25 & Acc@0.5 & Acc@0.25 & Acc@0.5 \\
      \midrule 						
       M3DRef-CLIP \cite{zhang2023multi3drefer} 			
       &33.46 &28.22 &31.61 &25.61 &\textbf{46.46} &39.90 &17.73 &21.97 &16.85 &26.13 &10.52\\
      MiKASA \cite{chang2024mikasa} &40.84&32.61 &45.49 &36.07 & 8.37 &50.74 &23.15 &15.80 &13.17  & 19.89& 6.64\\
      3D Encoder+T-Trans.  						
       &34.54 &27.78 &35.44 &27.71 & 28.29 &36.71 &29.37 &15.12 &12.51 &15.14 &13.15\\
      4D Encoder+T-Trans.  								
       &45.46 &37.12 &48.02 &38.49 & 27.55 &49.37 &40.76 &19.75 &16.78 &20.13 &17.57\\
      \textbf{\methodname{}} 									
       &\textbf{49.95} &\textbf{40.76} &\textbf{52.39} &\textbf{41.89} &32.88 &\textbf{55.44} &\textbf{43.80} &\textbf{34.76} &\textbf{29.87} &\textbf{36.45} &\textbf{32.70}\\		
      \midrule  
      \textbf{\methodname{}}\textit{+CLIP} 
       &58.23 &47.13 &61.66 &48.96 &34.30 &66.33 &52.41 &59.43 &51.15 &62.17 &56.68\\ 	
      \textbf{\methodname{}}\textit{+EntitySAM} 
       &\textbf{62.12}	&\textbf{50.06} &\textbf{65.67} &\textbf{51.89}&\textbf{37.27} &\textbf{70.63} &\textbf{55.44} &\textbf{67.06} &\textbf{58.04} &\textbf{70.57} &\textbf{64.77}\\ 					
      \bottomrule
  \end{tabular}
\vspace{-0.3cm}
\end{table*}

\begin{table}[htbp]
 \caption{\textbf{Ablation study on key components.} We evaluate the contributions of the VANA and RCA modules by removing each from the full model. All accuracy metrics are evaluated at an IoU threshold of 0.25.}
    \label{tab:ablation_study}
    \centering
    \fontsize{8pt}{9pt}\selectfont
    \setlength{\tabcolsep}{5pt}
    \begin{tabular}{l|cccc}
        \toprule
        \textbf{Variant} & \textbf{Overall} $\uparrow$ & \textbf{Pos.} $\uparrow$ & \textbf{Neg.} $\uparrow$ & \textbf{Temporal} $\uparrow$ \\
        \midrule
        Full Model & \textbf{43.61} & \textbf{47.25} & \textbf{31.99} & \textbf{52.79} \\
        \textit{w/o RCA-local}    &39.95 &43.19 &29.60 &48.11 \\
        \textit{w/o RCA-global}   &40.83 &44.14 &30.25 &49.12 \\
        \textit{w/o VANA}         &41.98 &45.51 &30.72 &50.43 \\
        \bottomrule 																	
    \end{tabular}
\vspace{-0.3cm}
\end{table}

\subsection{4DVG Results} 

\paragraph{Quantitative Comparison.}
As shown in Table \ref{tab:main_results}, our method consistently outperforms all baselines, demonstrating that the core challenge in 4DVG lies in spatio-temporal reasoning rather than mere semantic recognition. Compared with static 3D baselines, \methodname{} improves overall accuracy from 36.46\% to 43.61\%, showing that our architecture effectively learns robust dynamic representations from point cloud sequences. Furthermore, our method outperforms the simple temporal baseline (4D Encoder+T-Trans.), demonstrating that dynamic localization demands explicit modeling of occlusions and inter-object relations beyond naive multi-frame integration. Additionally, incorporating 2D features further improves accuracy by compensating for the texture deficiency in sparse point clouds. Similar to the existing method (M3DRef-CLIP \cite{zhang2023multi3drefer}) which enrich object representations by fusing encoded 2D features projected from multi-view perspectives, integrating such dense semantics yields substantial performance gains. Notably, directly reusing our first-stage EntitySAM features (\methodname{}\textit{+EntitySAM}) achieves the highest accuracy while avoiding costly point-to-image projections and heavy CLIP encoding. This demonstrates that reusing these lightweight first-stage features provides the optimal balance between robust semantic grounding and computational efficiency.
While 3D baselines achieve slightly higher negative accuracy by treating each timestep independently to avoid predicting false boxes for invisible targets, this single-frame paradigm inherently fails to maintain consistent localization through occlusions, resulting in poor temporal accuracy.

\paragraph{Cross-Scene Evaluation.}
Table \ref{tab:generalization} presents the cross-scene generalization results on the unseen DAVIS and HOI4D subsets. Our \methodname{} consistently outperforms all baselines, demonstrating the inherent advantage of our 4D framework in capturing dynamic spatio-temporal dependencies. The performance drop on HOI4D compared to DAVIS reflects a genuine semantic domain gap, as HOI4D focuses on first-person hand-object interactions that are under-represented in our predominantly third-person training set. Crucially, while integrating 2D semantic features effectively compensates for the texture deficiency of sparse point clouds, static 2D priors inherently fall short in resolving the spatio-temporal alignment required for dynamic scenes. This limitation is clearly evidenced by M3DRef-CLIP, which yields a mere 21.97\% accuracy compared to our 34.76\% because static 2D CLIP features cannot substitute for the explicit temporal reasoning required for consistent dynamic localization.

\paragraph{Qualitative Comparison.}
Figure \ref{fig:qualitative} presents qualitative comparisons in challenging dynamic scenarios involving both visually similar distractors (multiple ``car'' or ``man'') and intermittent target occlusions. Static 3D methods rely on single-frame predictions, leading to temporally inconsistent localization and a failure to correctly ground the text. Meanwhile, simple 4D temporal aggregation baselines struggle to capture critical motion cues, making them prone to mislocalizing to similar distractors. In contrast, our method overcomes these limitations via dedicated 4D spatio-temporal modeling. Specifically, the VANA module selectively aggregates valid temporal cues to suppress hallucinations during intermittent occlusions, while the RCA module resolves geometric ambiguities among co-visible candidates via sequence-level cross-object reasoning.

\begin{figure}[tb]
  \centering
  \includegraphics[width=1.0\linewidth]{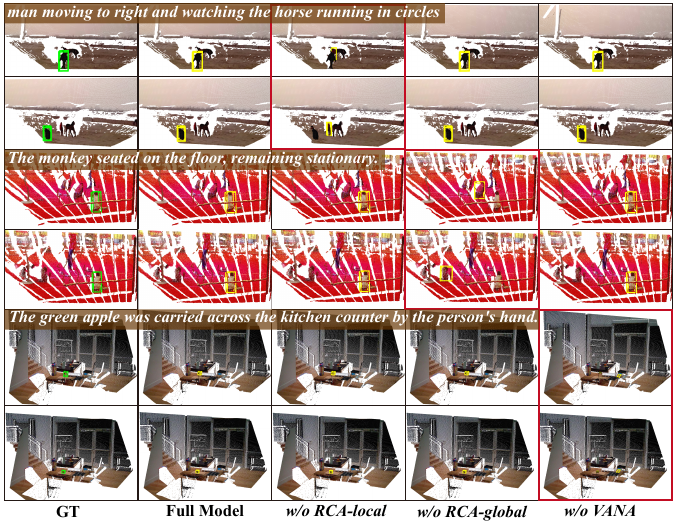}
  \caption{\textbf{Visualization of ablation studies.} Green and yellow boxes denote ground truth (GT) and predictions, while incorrect predictions are highlighted with red borders.
   }
  \label{fig:ablation}
    \vspace{-0.6cm}
\end{figure}

\subsection{Ablation Studies} 
Table \ref{tab:ablation_study} shows that removing any component consistently degrades all metrics, confirming their complementary roles in 4DVG. Removing RCA-local causes the largest drop (3.66\% overall, 4.06\% positive, and 4.68\% temporal), indicating that per-frame geometric disambiguation among co-visible candidates is indispensable for distinguishing visually similar distractors and provides the foundation for subsequent temporal modeling. Removing RCA-global leads to a 2.78\% overall and 3.67\% temporal drop, validating that language-conditioned temporal readout and sequence-level cross-object reasoning are crucial for capturing long-range dependencies and maintaining consistent tracking. In comparison, removing VANA yields a smaller overall drop (1.63\%) but a notable temporal degradation (2.36\%), confirming that validity-masked neighbor attention is essential for reliable aggregation under intermittent observations, preventing hallucinations when the target is temporarily invisible. As shown in Figure \ref{fig:ablation}, omitting RCA causes mislocalization among similar distractors, while removing VANA leads to localize irrelevant objects, validating their respective roles in resolving visual ambiguities and encoding early dynamic cues.


\section{Conclusion}
In this work, we present \name{} and \methodname{}, a comprehensive benchmark and a novel localization framework that together advance open-world 4DVG in dynamic point cloud sequences. \name{} provides large-scale linguistic supervision across diverse indoor and outdoor environments and establishes the first standardized evaluation protocol for assessing spatio-temporal localization under realistic dynamic conditions. \methodname{} addresses the core challenges of 4DVG through visibility-aware neighbor attention to handle intermittent observations and hierarchical relational context aggregation to capture spatio-temporal dependencies. Extensive experiments demonstrate that our method significantly outperforms existing baselines, validating the effectiveness of explicit dynamic modeling over static adaptation.

{
    \small
    \bibliographystyle{ieeenat_fullname}
    \bibliography{main}
}

\clearpage
\setcounter{page}{1}
\maketitlesupplementary

\begin{figure*}[htb]
  \centering
  \includegraphics[width=1.0\linewidth]{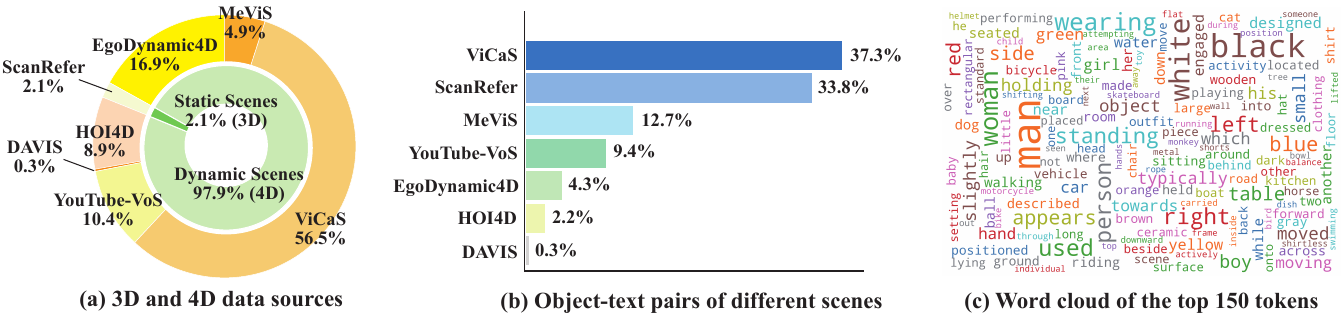}
  \caption{\textbf{Statistical overview of the \name{} benchmark.} (a) shows the distribution of scene counts across different source datasets. (b) provides the number of object-text grounding pairs per dataset. (c) highlights the diverse vocabulary covering dynamic actions, spatial relations, and object attributes. }
  \label{fig:datasource}
\end{figure*}

\section{4D Box Annotation}

Most 4D bounding box annotations are derived from segmentation masks in the original videos, yet noise is inevitably introduced during their mapping to 3D space. To ensure that the 4D bounding boxes tightly align with object boundaries, we propose a geometry-based verification pipeline. Unlike conventional methods that rely on heuristic global thresholds or frame-wise processing, our approach dynamically adapts to the intrinsic geometric structure of each instance, thereby enhancing reliability across both spatial and temporal dimensions. The pipeline proceeds in three key steps:
\subsection{Adaptive Density-Aware Clustering.} 
Conventional clustering algorithms typically rely on fixed, heuristic parameters, which inevitably fail when applied to monocular point clouds characterized by severe scale ambiguity and non-uniform density. To circumvent this, we propose a data-driven clustering mechanism. We first estimate the local spatial density of the voxelized point cloud $\mathcal{P}_{vox}$ by computing the mean $k$-nearest neighbor distance $\bar{d}_{knn}$ ($k=10$). This metric dynamically dictates the adaptive neighborhood radius $\epsilon = 2 \cdot \bar{d}_{knn}$ for the DBSCAN algorithm, yielding a set of disjoint clusters $\mathcal{C} = \{C_i\}$. Furthermore, we identify the dominant cluster $C_{max} = \arg\max_{C_j \in \mathcal{C}} |C_j|$ as the main target proxy. From $C_{max}$, we distill object-specific geometric priors: the depth bounds $[d_{min}, d_{max}]$, the 3D centroid $\mathbf{c}_{max}$, and the diagonal length of its axis-aligned bounding box $l_{diag}$. These priors serve as a dynamic reference baseline, entirely eliminating the need for manual threshold tuning.
\subsection{Dual-Constraint Cluster Filtering.} 
The 2D-to-3D lifting process inherently introduces spurious floating artifacts and background outliers. Instead of applying naive global truncation, we formulate a self-supervised filtering mechanism that evaluates each remaining cluster $C_j$ against the instance-specific priors extracted from $C_{max}$. We impose two strict geometric constraints:
\begin{itemize}
    \item \textit{Depth Consistency:} The mean depth of cluster $C_j$, defined as $\bar{d}_j = \frac{1}{2}(\max_{\mathbf{p} \in C_j} d(\mathbf{p}) + \min_{\mathbf{p} \in C_j} d(\mathbf{p}))$, must fall strictly within the depth bounds of the dominant cluster ($d_{min} \leq \bar{d}_j \leq d_{max}$). This effectively severs artifacts floating anomalously along the Z-axis.
    \item \textit{Spatial Proximity:} The Euclidean distance between the cluster's centroid $\mathbf{c}_j$ and the dominant centroid $\mathbf{c}_{max}$ must not exceed the target's spatial extent ($\|\mathbf{c}_j - \mathbf{c}_{max}\|_2 \leq l_{diag}$). This discards distant background clutter while preserving spatially coherent fragments belonging to the same physical entity.
\end{itemize}
A cluster is retained as a valid foreground component if and only if it simultaneously satisfies both constraints, ensuring high-fidelity 3D geometry.
\subsection{Global Temporal Validation.} 
While frame-wise spatial denoising mitigates local artifacts, monocular reconstructions frequently suffer from temporal degradation due to severe dynamic occlusions or view-dependent depth failures. To improve data reliability from the spatial to the temporal dimension, we introduce a global, sequence-level validation mechanism. Let $n_{orig}$ denote the number of originally projected points for a target, and let $n_{ret}^t$ denote the points retained after our spatial filtering at timestamp $t$. If the retained points $n_{ret}^t$ are less than half of the original number $n_{orig}$, frame $t$ is flagged as experiencing severe reconstruction degradation. We then compute the cross-frame valid temporal ratio for each target. If the proportion of valid frames across the entire sequence falls below a predefined threshold $\tau_{valid}$, the 3D mask label for this target is deemed globally unreliable and systematically discarded.

\begin{table*}[htbp]
 \caption{Dataset statistics and split details for each subset.}
    \centering
    \fontsize{9pt}{10pt}\selectfont
    \setlength{\tabcolsep}{5pt}
    \begin{tabular}{l|cc|cccc}
        \toprule
        \multirow{2}{*}{\textbf{Data Source}} & 
        \multicolumn{2}{c|}{\textbf{Total}} & 
        \multicolumn{4}{c}{\textbf{Split}} \\
        \cmidrule(lr){2-3} \cmidrule(lr){4-7}
         & Scenes & Desc. & Train Scenes & Train Desc. & Test Scenes & Test Desc. \\
        \midrule
        MeViS           & 1,623  & 17,283  & 1,578 & 16,695  & 45     & 588   \\
        ViCaS           & 18,855 & 50,894  & 16,227 & 43,508  & 2,628  & 7,386 \\
        YouTube-VOS     & 3,465  & 12,847  & 3,118  & 11,608  & 347    & 1,239 \\
        EgoDynamic4D    & 5,668  & 5,932   & 5,164  & 5,412   & 504    & 520   \\
        ScanRefer       & 703   & 46,173  & 703    & 46,173  & --     & --    \\
        \midrule
        HOI4D           & 2,966  & 2,966   & --     & --      & 2,966  & 2,966 \\
        DAVIS           & 90     & 395     & --     & --      & 90     & 395   \\
        \midrule
        \textbf{Total}  & \textbf{33,370} & \textbf{136,490} & \textbf{26,790} & \textbf{123,396} & \textbf{6,580} & \textbf{13,094} \\
        \bottomrule
    \end{tabular}
    \label{tab:dataset_split}
    \vspace{-0.3cm}
\end{table*}

\section{Dataset Details}
\subsection{Sources}
Table \ref{tab:dataset_split} summarizes the statistics and split protocol of our benchmark, which comprises 33,370 scenes and 136,490 target-aligned descriptions in total. The training set includes 26,790 scenes and 123,396 descriptions drawn from MeViS \cite{ding2023mevis}, ViCaS \cite{athar2025vicas}, YouTube-VOS \cite{xu2018youtube}, EgoDynamic4D \cite{huang2026understanding}, and ScanRefer \cite{chen2020scanrefer}, covering diverse indoor and outdoor environments and egocentric interactions. Notably, HOI4D \cite{liu2022hoi4d} and DAVIS \cite{perazzi2016benchmark} are strictly held out for cross-dataset generalization evaluation only. They are entirely excluded from training to assess the model’s ability to transfer to unseen domains with distinct dynamic patterns and annotation styles. This separation ensures that reported generalization performance reflects true open-world adaptability rather than memorization of domain-specific priors.

Figure \ref{fig:datasource} provides a comprehensive statistical overview of the \name{} benchmark. (a) shows the distribution of scene counts across source datasets, revealing that ViCaS constitutes the largest share. (b) details the number of object-text grounding pairs per dataset. (c) presents a word cloud of natural language annotations, highlighting a rich vocabulary spanning dynamic actions (such as ``moving'', ``riding'', ``walking''), spatio-temporal relations (such as ``across'', ``towards'', ``over''), and object attributes, which collectively provide diverse linguistic supervision for open-world 4D visual grounding (4DVG).

\subsection{Open-World Diversity}
\label{sec:openworld}
Our benchmark targets open-world 4DVG by localizing arbitrary dynamic referents specified through free-form language, without relying on any closed object taxonomy or fixed action vocabulary. \name{} comprises approximately 33K dynamic scenes and 136K referring expressions aggregated from heterogeneous sources. To quantify this linguistic diversity, we employ the LLM to automatically parse target object categories and action phrases across the entire corpus. This analysis reveals a long-tailed vocabulary encompassing about 3.7K object categories and 15K distinct action phrases. Rather than being constrained by a fixed label inventory, the sheer scale and open-endedness of this vocabulary fundamentally characterize the open-world nature of \name{}.

Given the extensive scale of our training set, the held-out evaluations do \emph{not} primarily introduce novel semantic category names because the object categories in HOI4D and DAVIS are almost entirely attested within \name{}-train. We emphasize, however, that 4D visual grounding is not mere closed-set category recognition. The core challenge lies in localizing the referent based on \emph{dynamic} cues such as motion, manipulation, and interaction described in free-form language. Accordingly, we quantify the open-world difficulty by evaluating both exact action-phrase novelty and the novelty of category-action compositions. Specifically, we examine whether a specific category cue and its corresponding exact action phrase co-occur within the \emph{same} training utterance, as detailed in Table \ref{tab:openworld_overlap}. HOI4D and DAVIS serve as unseen-scene evaluation benchmarks that share no video overlap with the training set. Because many descriptions within these suites rely on novel action phrases and unseen combinations of object categories and actions entirely absent during training, they provide a significantly stricter probe of open-world generalization than standard cross-scene validation alone.

The performance disparity between DAVIS and HOI4D further reveals the nuanced nature of open-world generalization in 4D visual grounding. While DAVIS primarily features third-person macroscopic rigid motions such as animals running or vehicles moving, these fundamental dynamic patterns and their linguistic descriptions are relatively well-represented in our training sources like YouTube-VOS and ViCaS. Consequently, as shown in Table \ref{tab:generalization} the model demonstrates strong cross-scene transferability on DAVIS despite the unseen environments. In stark contrast, HOI4D focuses on fine-grained, first-person hand-object interactions and complex manipulations. The severe domain gap in both egocentric visual perspectives and intricate interaction semantics leads to the remarkably low linguistic overlap and the consequent performance drop. This contrast underscores that true open-world 4D grounding requires not only adapting to novel scene layouts but also generalizing to entirely unseen dynamic behavioral paradigms.

\begin{table}[t]
\centering
\small
\caption{Linguistic overlap between test and training sets. ``Sample'' denote the coverage rates of test descriptions for action phrases and category-action compositions. The remarkably low overlap, especially on HOI4D, highlights the open-world challenge in generalizing to unseen dynamic actions.}
\label{tab:openworld_overlap}
\begin{tabular}{lccc}
\toprule
Split & Action phrase & Category+action & Sample \\
\midrule
Val & 46.1\% & 40.1\% & 9733 \\
HOI4D & 15.8\% & 2.1\% & 2966 \\
DAVIS & 38.0\% & 37.0\% & 395 \\
\bottomrule
\end{tabular}
\end{table}


\subsection{Coordinate system}
To ensure geometric consistency across multi-source sequences, we represent all point clouds and 4D bounding boxes in the standard OpenCV camera coordinate system (+X right, +Y down, +Z inward). This convention aligns with widely adopted benchmarks in 3D perception and multi-view geometry, such as Omni3D \cite{brazil2023omni3d} and KITTI \cite{geiger2012we}. This alignment facilitates seamless integration with existing 3D foundation models and prevents spatial misalignment during cross-modal projection.

\subsection{Visualization}
\begin{figure}[htb]
  \centering
  \includegraphics[width=1.0\linewidth]{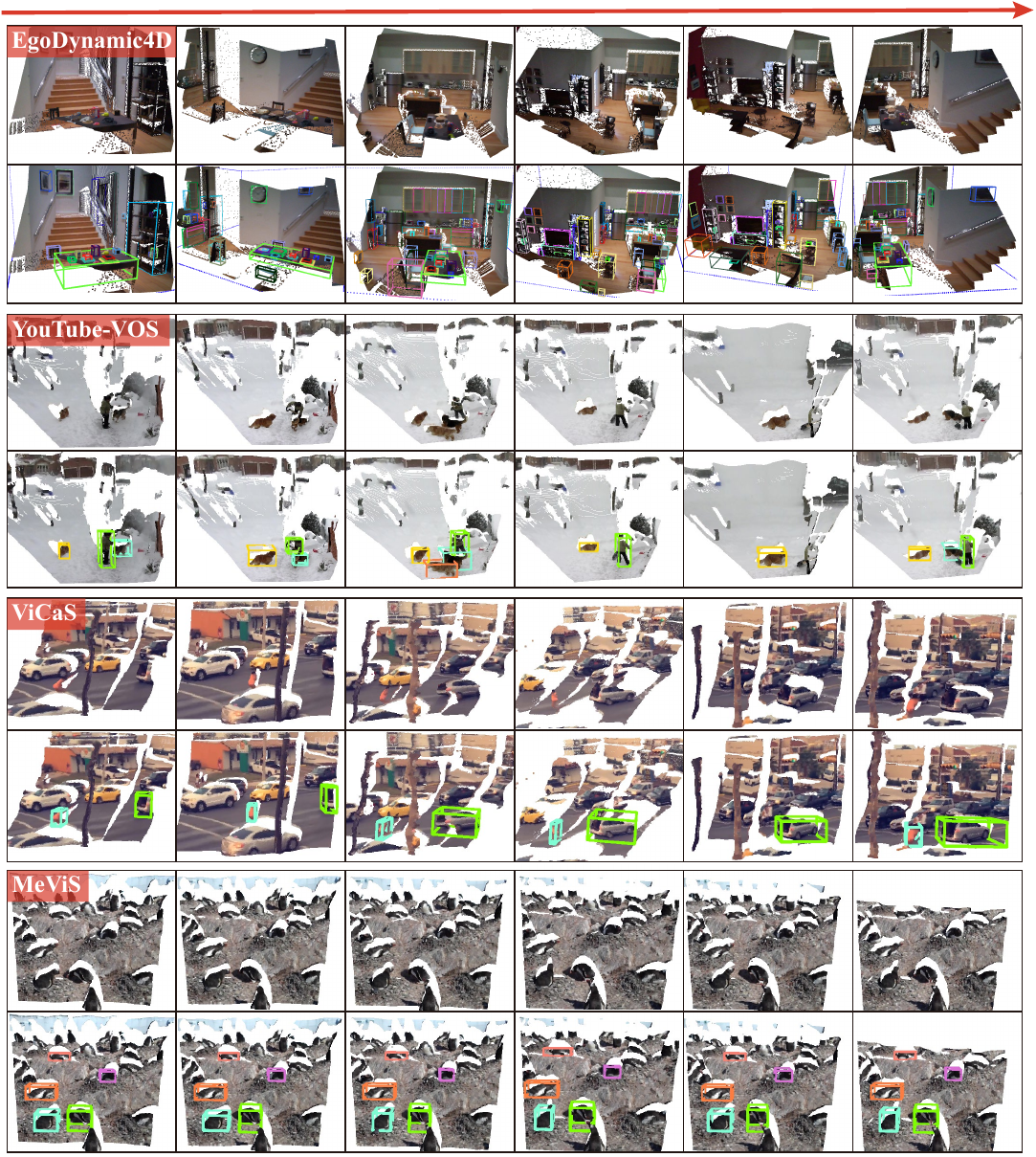}
  \caption{Visualization of representative point cloud sequences from our training subsets. Objects with detailed location annotations are highlighted by 3D bounding boxes in distinct colors to clearly differentiate various dynamic instances within the scenes.}
  \label{fig:visual}
\end{figure}

\begin{figure}[tb]
  \centering
  \includegraphics[width=1.0\linewidth]{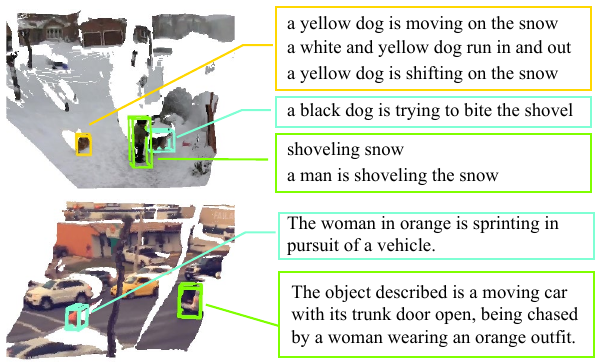}
  \caption{Visualization of object-text annotations.}
  \label{fig:text}
\end{figure}

Figure \ref{fig:visual} shows representative point cloud sequences from our training subsets, with ground-truth 4D bounding boxes annotated to identify the target object described by the corresponding natural language query. The examples span a wide range of environments, including indoor rooms and outdoor scenes, and exhibit substantial variation in scene geometry, motion, and sensor characteristics. This diversity underscores the open-world nature of our benchmark and the need for a unified framework that generalizes across highly heterogeneous 4D contexts. Figure \ref{fig:text} presents representative object-text pairs from our benchmark, where each example shows a point cloud with the ground-truth 4D bounding box highlighting the target referenced in the natural language description. In dynamic scenes, target descriptions predominantly rely on actions or spatial transitions to provide unambiguous specification.

\section{Implementation Details}

\subsection{Metrics}
Following standard 3DVG protocols \cite{chen2020scanrefer}, we first define \textbf{Overall Accuracy} to measure the model's instantaneous spatiotemporal awareness at each discrete timestep $t$. For a given timestep, the prediction is evaluated based on the visibility state. \textit{Visible Target:} If the ground-truth (GT) box exists, the Intersection-over-Union (IoU) between the predicted box and the GT box is computed. \textit{Invisible Target:} If no GT box exists (due to occlusion or reconstruction failure), the IoU is set to 1 if the model outputs no prediction (correct rejection), and 0 otherwise (false positive/hallucination). A prediction at timestep $t$ is considered correct if its IoU exceeds a threshold $\tau$. The overall accuracy is calculated as the ratio of correctly predicted timesteps to the total number of timesteps. We further decompose the overall metric into two sub-metrics: (i) \textbf{Positive Accuracy}, computed exclusively on timesteps with valid GT boxes to measure spatial localization precision; (ii) \textbf{Negative Accuracy}, computed on timesteps without GT boxes to quantify the model's ability to suppress hallucinations during unobserved periods.

Overall accuracy does not penalize temporal inconsistencies such as identity switches or intermittent tracking dropouts. To address this, we introduce \textbf{Temporal Accuracy} to assess whether the model maintains consistent tracking over the entire lifecycle of each object. For each predicted object instance $i$, we compute its Temporal Mean IoU (T-mIoU) by averaging the per-frame IoUs across all timesteps in the sequence:
\begin{equation}
    \text{T-mIoU}_i = \frac{1}{L} \sum_{t=1}^{L} \text{IoU}(b_i^t, \hat{b}_i^t),
\end{equation}
where $b_i^t$ and $\hat{b}_i^t$ denote the GT and predicted boxes at timestep $t$, $L$ is the sequence length. Note that for invisible timesteps, the IoU follows the same visibility-aware rule defined above. An object is deemed effectively tracked if $\text{T-mIoU}_i > \tau$. The temporal accuracy is defined as the ratio of effectively tracked objects to the total number of annotated targets. We report all metrics at thresholds $\tau \in \{0.25, 0.5\}$ as Acc@25 and Acc@50 following established 3DVG conventions.

\subsection{Settings}
Our model is trained on two 80GB NVIDIA A800 GPUs. The training process spans 30 epochs with a global batch size of 32. We utilize Stochastic Gradient Descent (SGD) as the optimizer, configured with a momentum of 0.9. The learning rate is initialized at 0.02 and systematically decayed by 50\% every 5 epochs starting from the 10th epoch to 20th epoch. The balancing weight for the InfoNCE loss is empirically set to $\lambda = 1.0$. Our data sampling strategy randomly draws 32 candidate point clouds per scene during training; conversely, during inference, all candidate proposals within a given scene are processed to ensure comprehensive target localization. We adopt a pre-trained BERT as the text encoder, keeping the bottom 8 layers frozen, while the upper layers are jointly optimized with the visual backbone in an end-to-end manner.

\begin{figure*}[htb]
  \centering
  \includegraphics[width=1.0\linewidth]{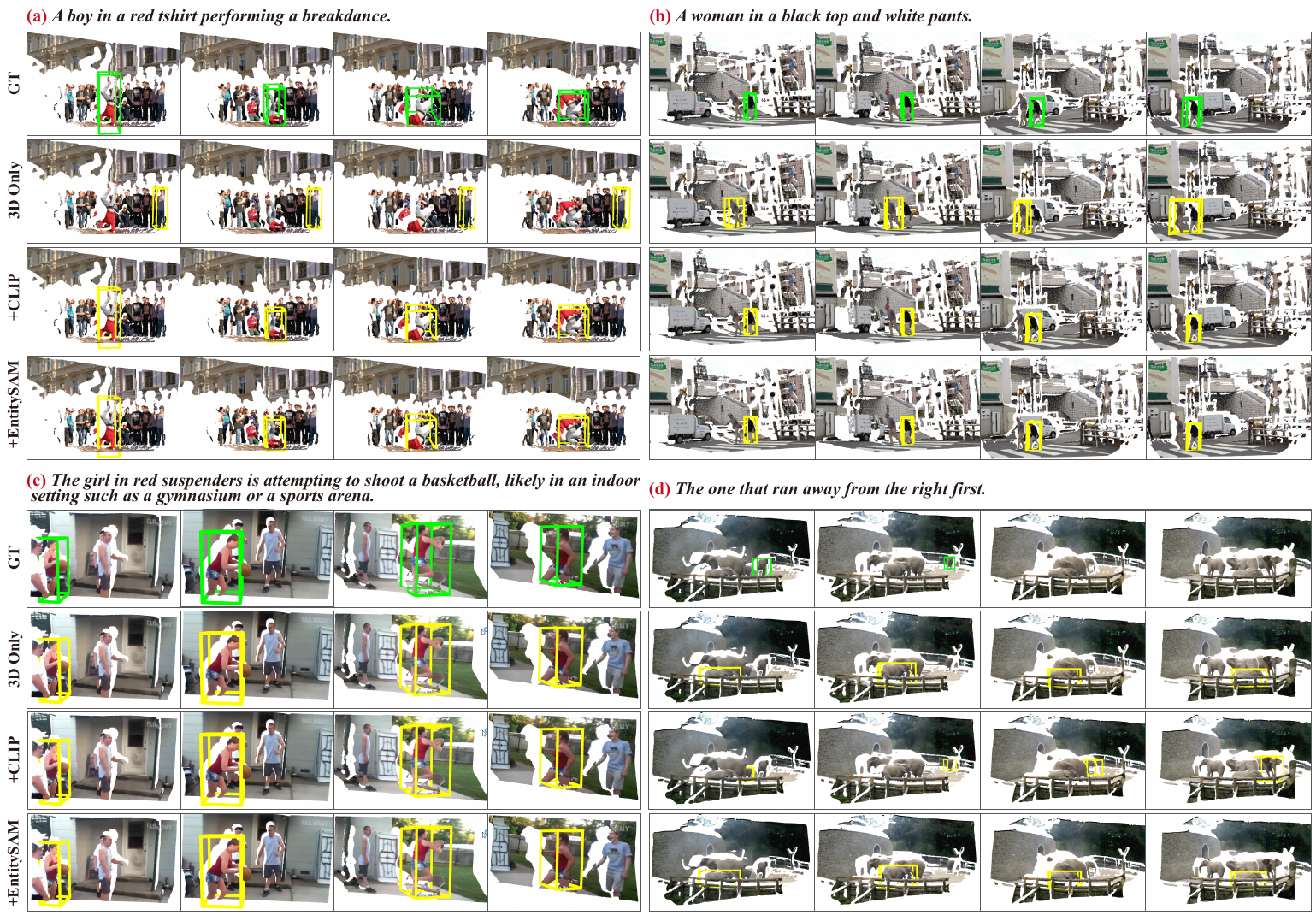} 
  \caption{\textbf{Qualitative analysis of 2D feature integration.} Green and yellow boxes denote ground truth and correct predictions. Incorporating 2D semantics effectively resolves ambiguities based on static visual attributes (a, b). However, when the description relies entirely on dynamic positional changes without explicit object names (d), all methods fail, demonstrating that 2D features only supplement static cues and cannot replace explicit 4D spatio-temporal reasoning.}
  \label{fig:2d_feat_analysis}
\end{figure*}

\subsection{Baselines}
We select two representative 3DVG methods as baselines, covering distinct technical paradigms in vision-language alignment: MiKASA \cite{chang2024mikasa} and M3DRef-CLIP \cite{zhang2023multi3drefer}. While both follow a detect-then-localize pipeline, they differ fundamentally in their feature extraction and reasoning mechanisms. MiKASA excels in spatial reasoning by employing a scene-aware encoder and a multi-key-anchor technique to explicitly model pairwise relationships between the target object and surrounding anchors. In contrast, M3DRef-CLIP emphasizes 2D-3D cross-modal transfer by jointly training with a 3D instance segmentation network (PointGroup \cite{jiang2020pointgroup}) and enriching 3D proposals with 2D CLIP features extracted via online multi-view rendering. 

Since these baselines are inherently designed for static 3D scenes with a strict single-target assumption, they cannot natively handle the temporal dynamics and intermittent visibility of 4DVG. Therefore, we adapt them to the 4DVG setting via per-frame inference, introducing minimal but necessary modifications. For MiKASA, which assumes the target is invariably present in the input scene and thus fails on non-visible frames, we append an additional MLP classifier after the transformer decoder to predict target existence. For M3DRef-CLIP, which relies on closed-set semantic categories to guide PointGroup's clustering process, we adapt it to our open-vocabulary setting by injecting pre-extracted, class-agnostic object boxes (from a frozen segmentation model) to guide proposal generation, and we adopt its default confidence threshold of 0.05 to determine target existence. To ensure a fair comparison, all baselines are re-implemented under identical training configurations and share the same object candidate extraction module as our method to eliminate detection bias.

Furthermore, to explicitly demonstrate that the performance gains of our method stem from the proposed 4D temporal reasoning module rather than the straightforward aggregation of multi-frame information, we construct two additional temporal baselines. The first is \textbf{3D Encoder + Temporal Transformer}, which extracts static 3D features independently for each frame and subsequently aggregates the sequential features via a standard temporal Transformer. The second is \textbf{4D Encoder + Temporal Transformer}, which utilizes a 4D encoder to capture basic spatiotemporal patterns before feeding them into the same temporal Transformer. These baselines are specifically designed to verify that naive multi-frame aggregation, even when equipped with 4D feature extractors, falls short of our dedicated 4D temporal reasoning mechanism.

\paragraph{Other Methods} One might question why recent high-performing 3DVG methods, such as single-stage models (TSP3D \cite{guo2025text}, PV-Ground \cite{shang2026pv}) and LLM-augmented frameworks (ViewSRD \cite{huang2025viewsrd}), are absent from our baselines. We exclude single-stage approaches because their bounding box regression networks are inherently tailored to densely annotated, closed-set point clouds and rely heavily on predefined category supervision. Our preliminary attempts to train them directly on our open-world 4DVG data yielded extremely low box accuracy, rendering them unsuitable for category-agnostic dynamic environments. Furthermore, we intentionally omit LLM-driven methods to ensure a fair and rigorous comparison. The open-world grounding capability of our framework stems from the scale and scene diversity of our 4D dataset, whereas leveraging LLMs shifts the reasoning burden to external language priors. Incorporating such massive models would not only violate our data-centric principle but also incur prohibitive computational overhead, thereby confounding the evaluation of our core 4D spatio-temporal contributions.

\section{Additional Experiments and Analysis}
\label{sec:additional_experiments}


\subsection{Impact of 2D Semantic Features}
\label{subsec:2d_features}
To further investigate the role of 2D semantic features in 4D visual grounding, we present a qualitative comparison across different feature configurations in Figure~\ref{fig:2d_feat_analysis}. When textual descriptions heavily rely on static visual attributes, such as specific clothing colors in (a) ``A boy in a red tshirt performing a breakdance'' or (b) ``A woman in a black top and white pants'', integrating 2D features from EntitySAM or CLIP significantly improves localization compared to using 3D geometry alone. The sparse nature of point clouds often lacks the texture required to distinguish these fine-grained appearances, making 2D semantics a highly valuable supplement. Furthermore, when a description provides a comprehensive combination of distinct visual attributes and explicit actions, all model variants successfully localize the target (Figure~\ref{fig:2d_feat_analysis} (c)). 

However, a critical limitation of 2D features emerges when the language query omits static object names or attributes entirely and focuses purely on complex spatiotemporal dynamics. As demonstrated in Figure~\ref{fig:2d_feat_analysis} (d) with the description ``The one that ran away from the right first'', all methods augmented with 2D features fail to identify the correct target. This failure case reveals that 2D priors can only supplement static semantic cues and are inherently incapable of resolving ambiguities that require reasoning over dynamic positional changes and temporal interactions. Consequently, rich static semantics cannot replace the fundamental need for dynamic relational understanding in open-world 4D environments.

\subsection{Text Encoder Ablation.}

\begin{table}[tbp]
 \caption{\textbf{Ablation study on text encoders.} All accuracy metrics are evaluated at an IoU threshold of 0.25.}
  \label{tab:ablation_text}
    \centering
    \fontsize{8pt}{9pt}\selectfont
    \setlength{\tabcolsep}{5pt}
    \begin{tabular}{l|cccc}
        \toprule
        \textbf{Text Encoder} & \textbf{Overall} $\uparrow$ & \textbf{Pos.} $\uparrow$ & \textbf{Neg.} $\uparrow$ & \textbf{Temporal} $\uparrow$ \\
        \midrule
        BERT \cite{kenton2019bert} &43.61 &47.25 & 31.99 &52.79 \\
        RoBERTa \cite{liu2019roberta}    & 44.11 &48.31 &30.71 &53.07 \\
        T5 \cite{raffel2020exploring}  &44.20 &48.34 &31.00 &53.27 \\
        \bottomrule 																	
    \end{tabular}
\vspace{-0.3cm}
\end{table}
We replace the text encoder (BERT \cite{kenton2019bert}) with two alternative models under identical training configurations (freezing all parameters except the last four layers): RoBERTa \cite{liu2019roberta}, a robustly optimized BERT variant sharing the same Transformer architecture, and T5 \cite{raffel2020exploring}, which employs a distinct encoder-decoder pretraining paradigm. As shown in Table \ref{tab:ablation_text}, switching to RoBERTa or T5 yields only marginal improvements, while negative accuracy even slightly decreases. These results confirm that text encoding capacity is not the bottleneck of 4DVG; rather, the primary challenges lie in temporal reasoning over dynamic point cloud sequences and spatio-temporal cross-modal alignment, which cannot be addressed by simply upgrading the language encoder. We further note that large language models (LLMs) are intentionally excluded from our framework. The open-world generalization of our approach stems from the scale and scene diversity of ReferAny4D-136K, rather than external linguistic priors. Incorporating LLMs would shift the reasoning burden to pre-trained language knowledge, and incur prohibitive computational overhead, thereby confounding the evaluation of our core 4D spatio-temporal contributions.

\end{document}